\documentclass[journal]{IEEEtran}
\usepackage{microtype}
\usepackage{xspace}
\usepackage{placeins}
\usepackage{graphicx,booktabs,multirow,xcolor}
\usepackage{tikz}
\usetikzlibrary{arrows.meta,positioning,fit,calc}
\usepackage{refcount}
\usepackage[numbers,sort&compress]{natbib}

\usepackage{url}
\usepackage{xurl}
\usepackage{amsmath,amssymb,mathtools,amsthm,bm,nicefrac}
\usepackage{algorithm,algorithmic}
\usepackage[hidelinks]{hyperref}
\usepackage[capitalize,noabbrev]{cleveref}

\theoremstyle{plain}
\newtheorem{theorem}{Theorem}
\newtheorem{proposition}[theorem]{Proposition}
\newtheorem{lemma}[theorem]{Lemma}

\AddToHook{env/proposition/begin}{\crefalias{theorem}{proposition}}
\AddToHook{env/lemma/begin}{\crefalias{theorem}{lemma}}
\AddToHook{env/corollary/begin}{\crefalias{theorem}{corollary}}
\theoremstyle{definition}
\newtheorem{definition}{Definition}
\newtheorem{assumption}{Assumption}
\theoremstyle{remark}

\newcommand{\method}{TR\xspace}
\newcommand{\methodfull}{teacher replay\xspace}
\newcommand{\E}{\mathbb{E}}
\newcommand{\lbar}{\bar{\ell}}
\newcommand{\ystar}{y^{\star}}
\newcommand{\yrep}{y'}
\newcommand{\tdir}{g}
\newcommand{\etal}{et al.}
\newcommand{\tgt}[1]{\textsf{#1}}

\begin{document}

\title{Teacher Replay: Effective and Verifiable Auditing of Prompt Use in Distilled Language Models}
\author{Zhongliang~Guo,
        Yan~Lin,
        Shuxin Li,
        Daizong~Liu,
        and~Chun Pong Lau
\thanks{Zhongliang Guo is with the School of Computer Science, University of St Andrews, St Andrews, U.K. (email: guo\_zhongliang@hotmail.com).}%
\thanks{Yan Lin is with the School of Computing, Newcastle University, Newcastle upon Tyne, U.K. (email: y.lin64@ncl.ac.uk).}%
\thanks{Shuxin Li is with the College of Computing and Data Science, Nanyang Technological University, Singapore. (email: shuxin.li@ntu.edu.sg).}%
\thanks{Daizong Liu is with the Institute for Math \& AI, Wuhan University, Wuhan, China (email: daizongliu@whu.edu.cn).}%
\thanks{Chun Pong Lau is with the Department of Data Science, City University of Hong Kong, Hong Kong, China (email: cplau27@cityu.edu.hk).}%
\thanks{Corresponding authors: Chun Pong Lau.}%
}

\markboth{arXiv Pre-Print}%
{Guo \MakeLowercase{\textit{et al.}}: Teacher Replay: Auditing Prompt Use in Distilled Language Models}

\maketitle

\begin{abstract}
Open-weight chat models are increasingly post-trained on prompts collected from real users, with responses regenerated by a public teacher model and the prompt tokens masked out of the training loss.
Those who contributed the prompts may want to verify whether a released model was trained on them, a question of accountability that the developer need not answer.
This is hard: the prompt was not a training target, and the owner never sees the trained response.
The published prompt-only audits we evaluate, which test the likelihood of the prompt or inspect the model's own generations, stay at or near chance in this regime or recover only part of the training signal, which is a shift of the model toward the teacher's responses for that prompt.
We propose teacher replay, which lets the data owner reproduce the hidden step of the pipeline: the public teacher regenerates fresh responses for the owner's prompts, and the model's preference for them is calibrated against shadow students distilled the same way.
An exact randomization test against prompts that the owner withheld at random then decides whether the submitted prompts were used, with a false-positive rate valid for any score distribution.
We also analyze when replays carry the signal and how many prompts an owner needs.
On distilled students of various sizes, teacher replay detects prompt use better than every prompt-only audit we evaluate, and its length-aware variant needs fewer than half as many prompts as the strongest of them on a diluted training mix. Our code is available at \url{https://github.com/ZhongliangGuo/TeacherReplay}.
\end{abstract}


\section{Introduction}
\label{sec:intro}

\begin{figure}[t]
\centering
\includegraphics[width=\columnwidth]{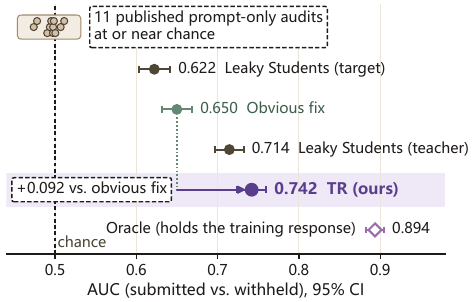}
\caption{Prompt-use audits of a Qwen2.5-7B student distilled from Qwen3-32B with masked prompts (AUC between submitted and withheld prompts, 95\% CI). Published prompt-likelihood and self-sample audits stay at or near chance, and calibrated self-sample audits recover only part of the signal. Teacher replay reaches 0.695 with a shadow on prompts disjoint from the trainer's mix and 0.742 when a second shadow covers the trainer's other prompts, without the training responses that an oracle uses to reach 0.894.}
\label{fig:teaser}
\end{figure}

\IEEEPARstart{O}{pen-weight} chat models are increasingly post-trained on prompts collected from real users, whose responses are regenerated by a stronger teacher model before supervised fine-tuning~\cite{zhao2024wildchat,zheng2024lmsys,lambert2024tulu,olmo2024olmo2,olmo2025olmo3,guo2025pca}.
This recipe distills the teacher's behavior into the student~\cite{hinton2015distilling,kim2016sequence}, and it trains only on the response tokens: the user's prompt is fed to the model as context while its own tokens are masked out of the loss~\cite{ouyang2022training,lambert2024tulu}.
An organization that released a prompt collection under a restrictive license, or a user who donated a random part of their chat logs to a research collection, may then want to verify whether those prompts were used to train a given open-weight model. Either needs a few dozen prompts or more.
Verifying such use is a question of accountability for the data that shape a model and of privacy for the people who wrote the prompts. A license, an opt-out request, or a data-protection right can be enforced only if its violation can be detected, and the developer of an open-weight model need not disclose its training prompts.

In this paper, we focus on this data-owner audit in the following setting.
The owner holds only their own prompts, a random part of which they withheld before release; the suspect model is open-weight; and its trainer, who does not adapt to the audit, regenerated the training responses with a public teacher (Section~\ref{sec:problem}).
The owner therefore has no copy of the training text: the prompt was not a training target, and the trained response is a random draw the owner has not seen.
Membership inference was designed for the opposite case, where the audited text is a training target~\cite{shokri2017membership,carlini2022membership,maini2024llm}.

Prompt-only audits fall roughly into three categories.
Prompt-likelihood audits test whether the prompt itself became more likely~\cite{yeom2018privacy,carlini2021extracting,shi2024detecting,zhang2025minkpp,kandpal2024user,maini2024llm}, self-sample audits inspect the model's own generations for the prompt~\cite{dong2024generalization,selfcritique,fu2024spvmia,tpd,minknn}, and calibrated audits compare such signals against reference models~\cite{leaky}.
Designed for other regimes, the published audits we evaluate in the first two categories stay near chance here, and the third recovers only part of a strong member signal.
As shown in Fig.~\ref{fig:teaser}, the published prompt-likelihood and self-sample audits reach an area under the ROC curve (AUC) of 0.474 to 0.511 on a 7B student, and calibrated self-sample audits reach 0.622 to 0.650.
Yet the same student separates submitted from withheld prompts with an AUC of 0.894 once the auditor is given the training responses.
A latent assumption shared by these methods underlies this failure: that training on a prompt leaves a first-order trace of known sign in the prompt's likelihood or in the shape of the model's own outputs, calibrated against reference models or not.
Under prompt-masked training on regenerated responses, the prompt is not a loss target, and the first-order trace of training is the model's attraction toward the teacher's responses for that prompt, which the prompt's likelihood and the model's own samples see only through an alignment with no definite sign (Section~\ref{sec:revisiting}).

An ideal audit should satisfy three requirements:
\begin{enumerate}
\item[(i)] It observes the first-order trace, the student's likelihood of the responses it was trained to imitate, without the training responses. Prompt-likelihood and self-sample audits miss it because they see only the prompt or the model's own samples.
\item[(ii)] It separates the owner-specific trace from the drift that distillation causes on every prompt. Audits calibrated against base, instruct, or self-generated references miss it, because these references did not go through the trainer's distillation.
\item[(iii)] It decides at the level of the data owner, who holds many prompts, with a false-positive rate that holds without assumptions on the score distribution or a public non-member set. Any per-prompt score can meet it through the owner's random split.
\end{enumerate}

If the auditor cannot see the response the model was trained on, it can still observe the model's attraction to it by replaying the trainer's data generation.
Teacher replay (\method) meets (i) with replays of the public teacher, (ii) with same-recipe shadow students, and (iii) with the owner's random split.
For each of the owner's prompts, \method samples new responses from the public teacher at the training recipe and scores the student's mean token log-likelihood of these replays, which share the expected training direction of the hidden response.
Prior work uses a student's likelihood of teacher outputs to detect distillation~\cite{rawat,chen2026poster} and membership~\cite{leaky}.
\method then subtracts the likelihood that same-recipe shadow students, distilled from the same teacher on other prompts from the trainer's prompt population, assign to the same replays, which cancels the drift every prompt receives during distillation.
Finally, \method compares the scores of the owner's submitted and randomly withheld prompts by an exact randomization test.
To first order in an idealized model of our trainer, the member shift of \method with summed token log-likelihoods is proportional to the variance of the teacher's training direction across prompts.

Our main contributions are as follows:
\begin{itemize}
\item We show that, under prompt-masked training on regenerated responses, the published prompt-only audits we evaluate stay at or near chance or recover only part of a strong member signal.
\item We propose \methodfull, a data-owner audit for this regime: it applies the replay score of distillation detection, calibrated against same-recipe shadow students~\cite{chen2026poster,leaky}, to an owner's prompts under prompt masking and decides at the owner level with an exact randomization test.
\item Our first-order analysis shows that any statistic computed without the training responses sees training only through an alignment with the prompt-specific teacher direction, same-recipe shadows on a mix like the trainer's remove a drift term quadratic in its size, and replays from another teacher or recipe keep only their alignment with the trainer's.
\item Controlled experiments cover Qwen2.5 and OLMo-2 students of 3B to 14B parameters, distilled from Qwen3 or phi-4 teachers with one pass over the submitted prompts. They show that \method, replaying every teacher the trainer used, with shadows from the trainer's prompt population, attains a higher AUC than every audit we evaluate that scores the prompt or the student's own samples on every target of Section~\ref{sec:exp} on which we compare them. Its length-aware variant needs fewer than half as many prompts as the strongest of these audits for an owner-level decision at $p<0.01$ on a diluted mix, whether its shadows are trained on part or all of the mix outside the owner's prompts. \method remains effective on a mix doubled to 130k prompts, at 14B parameters, on an OLMo-2 student that shares neither the tokenizer nor the lineage of its teacher, and with phi-4 as the teacher.
\end{itemize}

Section~\ref{sec:related} reviews related work, Section~\ref{sec:problem} states the threat model, Section~\ref{sec:revisiting} analyzes why prompt-only audits fail, Section~\ref{sec:method} presents \method and its analysis, and Section~\ref{sec:exp} evaluates it.

\section{Related Work}
\label{sec:related}

\noindent\textbf{Membership and dataset inference for language models.}
Membership inference asks whether a record was part of a model's training set~\cite{shokri2017membership,yeom2018privacy}.
For language models, the dominant signal is the likelihood of the record: the loss attack~\cite{yeom2018privacy}, its calibration by compression or by reference models~\cite{carlini2021extracting,carlini2022membership}, token statistics such as Min-K\% and Min-K\%++~\cite{shi2024detecting,zhang2025minkpp}, window-level comparisons with a reference model~\cite{chen2026wbc}, and the change of a record's likelihood under in-context probes~\cite{lu2026icpmia}.
Song and Shmatikov~\cite{song2019auditing} audited whether a user's texts were used to train a text-generation model, with a classifier trained on shadow models. User inference~\cite{kandpal2024user} and LLM dataset inference~\cite{maini2024llm} aggregate likelihood scores over the samples of one user or one dataset into a statistical test, the owner-level view we also take, and synthetic text can replace the held-out set of dataset inference~\cite{zhao2025synthdi}.
Careful evaluations showed that record-level attacks on large pre-trained models are often close to chance once members and non-members are drawn from the same distribution~\cite{duan2024membership,das2024blind}, and that a sound claim of training-data use requires a randomized design~\cite{zhang2025position}.
These methods score the audited text itself, so they need it to have been a training target; under prompt masking this fails for the only text the owner holds.

\noindent\textbf{Detecting post-training and distillation data.}
A second line of work detects post-training prompts without the training responses, using the model's own generations or a record's reference answer.
CDD~\cite{dong2024generalization} measures how peaked the model's samples are around its greedy answer, a trace that one random teacher response per prompt need not leave. To detect reinforcement-learning post-training data, Self-Critique and Entropy-Noise~\cite{selfcritique} compare entropy profiles of the model's answers and Min-kNN~\cite{minknn} measures the spread of its reasoning samples.
SPV-MIA~\cite{fu2024spvmia} calibrates a record's probabilistic variation against a reference fine-tuned on the target's generations.
TPD~\cite{tpd} targets distillation from reasoning models and scores the token-probability deviation of the student's greedy answer to a question.
Leaky Students~\cite{leaky} calibrates the student's token log-probabilities of its own samples against reference students, given the reference answer of the record; the teacher replays of \method need no recorded answer.
Divergence-in-behavior features~\cite{diba} train a classifier on the change of a model relative to its checkpoint before reinforcement learning, and PAMA~\cite{pama} and OP-Print~\cite{opprint} study membership in on-policy distillation and self-distillation, the former with access to the teacher.
Studies of the open OLMo pipelines found existing detectors near chance on real post-training data~\cite{olmodetect,wildtrace}.

\noindent\textbf{Knowledge distillation and teacher-based auditing.}
Sequence-level distillation trains a student on responses sampled from a teacher~\cite{hinton2015distilling,kim2016sequence}, the recipe behind much open instruction-tuning data~\cite{wang2023selfinstruct,mukherjee2023orca,ding2023enhancing,xu2025magpie,lambert2024tulu}.
Jagielski~\etal~\cite{jagielski2023students} showed that distilled students can expose information about their teachers' training data.
Leaky Students~\cite{leaky} also evaluates teacher-sampled trajectories as a variant of its record-level attack.
Rawat~\etal~\cite{rawat} compared a student's likelihood of a teacher's outputs with that of an earlier checkpoint to attribute the student to its teacher.
Chen and Du~\cite{chen2026poster} turn how well a suspect model predicts a teacher's reasoning outputs into a $p$-value with shadow models distilled from the teacher or trained on reference answers, and Shi~\etal~\cite{shi2025kdd} detect distillation of image models from a student's weights and a teacher's API.
\method builds on a distilled student's preference for its teacher's outputs, but asks which prompts a model was trained on, with references and a test for prompt-masked training.

\noindent\textbf{Auditing data use with statistical guarantees.}
Proactive approaches mark the data before use and later test for the marks, such as randomly published variants~\cite{huang2024proactive}, copyright traps~\cite{meeus2024traps}, canaries randomly included in one training run~\cite{steinke2023privacy}, and data watermarks~\cite{wei2024proving,rastogi2025stamp}.
They give calibrated false-positive rates but modify the data, which DPA~\cite{dpa} avoids by testing fingerprints of a model's outputs.
Palimpsestic membership inference~\cite{kuditipudi2025palimpsest} obtains exact tests from the random order of the model owner's training data.
\method also asks the owner to act before release, but randomizes which prompts are released instead of marking them, and compares their replay scores with those of the withheld rest by an exact randomization test~\cite{lehmann2005testing}.

\section{Problem Formulation and Threat Model}
\label{sec:problem}

\noindent\textbf{Post-training on regenerated responses.}
Let $p_\theta$ be a causal language model with parameters $\theta$, initialized from a base model $\theta_0$.
For a prompt $x$ and a response $y=(y_1,\dots,y_{|y|})$, we write the mean token log-likelihood as
\begin{equation}
\lbar_\theta(y\mid x)=\frac{1}{|y|}\sum_{t=1}^{|y|}\log p_\theta(y_t\mid x,y_{<t}).
\label{eq:lbar}
\end{equation}
The trainer collects prompts, regenerates a response for each with a public teacher $q(\cdot\mid x)$ at a sampling recipe $\rho$ (temperature, top-$p$, top-$k$), and obtains the training set $D=\{(x_i,\ystar_i)\}$ with $\ystar_i\sim q(\cdot\mid x_i)$.
Supervised fine-tuning (full or LoRA) then makes one pass over $D$ and maximizes the mean log-likelihood over all response tokens of each batch; the prompt tokens condition the model but carry no loss.
We call this prompt-masked training on regenerated responses, and we denote the released model by $\theta_D$.

\noindent\textbf{Data owner and audit.}
A data owner holds a set of prompts, for example donated chat logs or a released prompt collection.
Before the prompts leave the owner's control, a uniformly random subset $S$ is submitted (donated, sold, or released) and the rest is withheld as a control set $H$; a second withheld split $P$ can serve as a placebo.
This random split is the one step the audit asks of the owner before release; a hash commitment to it, published at release, lets a third party check that $S$ and $H$ were not chosen after the fact.
Later, the owner suspects that an open-weight model $\theta_D$ was trained on $S$ and tests the null hypothesis $H_0$ that the training data of $\theta_D$ does not depend on which prompts were submitted.
A data-owner audit maps the owner's prompts, the suspect model, and public resources to a $p$-value for $H_0$.

\begin{definition}[Effective and verifiable audit]
\label{def:audit}
An audit is \emph{verifiable} if, under $H_0$, its $p$-value satisfies $\Pr(p\le\alpha)\le\alpha$ for every level $\alpha\in(0,1)$, whatever the distribution of the scores it computes.
An audit is \emph{effective} if, when the submitted prompts were used, it rejects $H_0$ at level $\alpha$ with high probability from few prompts. We measure this by $n^\star$, the smallest number of submitted prompts at which $80\%$ of owners reach $p<\alpha$, and by the per-prompt AUC between submitted and withheld prompts.
\end{definition}

\noindent\textbf{Threat model.}
We consider an auditor who acts for the owner and has the following capabilities.
(1)~White-box access to the suspect model, as given by its open weights, so that it can compute $\lbar_{\theta_D}(y\mid x)$ for any $(x,y)$.
(2)~Query access to the public teacher or teachers that the trainer used and their sampling recipes, or to candidate teachers that include them.
(3)~Enough compute to fine-tune a few shadow students from the same base model with the trainer's fine-tuning recipe on other public prompts from the trainer's prompt population, which is also the owner's population (here, WildChat). (4)~Optionally, access to the public part of the trainer's mix.
The auditor does not know which of the owner's prompts are in $D$, does not see any training response $\ystar$, and has no access to the trainer's infrastructure.
The trainer need not cooperate but does not adapt to the audit: it trains on the submitted prompts, each with a single draw from a public teacher and recipe in the auditor's candidate set, does not rewrite the prompts, give the teacher a system prompt, or edit the responses, and releases the trained weights.

\section{Revisiting Prompt-Only Audits}
\label{sec:revisiting}

A prompt-only audit computes a statistic $\Phi(\theta;x,\xi)$ of the suspect model and a prompt, where $\xi$ collects the audit's own random seeds and reference models, and compares it between submitted and withheld prompts.
We analyze this comparison in an idealized first-order model of fine-tuning, which is standard for studying the effect of single training examples~\cite{koh2017understanding,pruthi2020tracin,jacot2018neural,malladi2023kernel}, and test its predictions on students trained with AdamW in Section~\ref{sec:exp}.

\begin{assumption}[First-order regime]
\label{ass:first-order}
Training performs one pass over $D$ with a step size $\eta$ small enough that $\eta|D|$ times the curvature of the loss is small, so that $\theta_D=\theta_0+\eta\sum_i\nabla\lbar_{\theta_0}(\ystar_i\mid x_i)$ and every statistic is expanded to first order in $\eta$.
The submitted and withheld prompts are drawn from the same distribution $\Pi_O$, and the rest of $D$, as well as $\xi$, is independent of which prompts were submitted and of the training responses of the owner's prompts.
\end{assumption}

The quantity that governs every audit is the teacher direction $\tdir_x=\E_{y\sim q(\cdot\mid x)}\nabla\lbar_{\theta_0}(y\mid x)$, the expected direction in which training on a teacher response for $x$ moves the student, together with its average $\bar\tdir=\E_{x\sim\Pi_O}\tdir_x$ over the owner's prompts.
Assumption~\ref{ass:first-order} uses a per-response loss, whereas our trainer averages the loss over the response tokens of a batch, which weights each pair by its length (Section~\ref{sec:method:theory}). Under LoRA, $\theta$ denotes the adapter weights.

\begin{lemma}[Member shift of an audit statistic]
\label{lem:shift}
Under Assumption~\ref{ass:first-order}, let $m_\Phi(x)=\nabla_\theta\E_\xi\Phi(\theta_0;x,\xi)$. The member shift $\Delta_\Phi=\E[\Phi(\theta_D;x,\xi)\mid x\in S]-\E[\Phi(\theta_D;x,\xi)\mid x\in H]$ satisfies
\begin{equation}
\Delta_\Phi=\eta\,\E_{x\sim\Pi_O}\bigl\langle m_\Phi(x),\,\tdir_x-\bar\tdir\bigr\rangle+O(\eta^2),
\label{eq:shift}
\end{equation}
and hence $|\Delta_\Phi|\le\eta\,\mathrm{sd}(m_\Phi)\,\mathrm{sd}(\tdir)+O(\eta^2)$, where $\mathrm{sd}(v)^2=\E\|v_x-\E v_x\|^2$.
\end{lemma}

\noindent\emph{Proof sketch.} To first order, each training pair $(x_i,\ystar_i)$ moves $\Phi$ by $\eta\langle\nabla\Phi,\nabla\lbar(\ystar_i\mid x_i)\rangle$. Only a submitted prompt's own pair differs between the arms in expectation, contributing $\eta\,\E\langle m_\Phi(x),\tdir_x\rangle$ against $\eta\,\E\langle m_\Phi(x),\bar\tdir\rangle$ for any other pair, which gives Eq.~\eqref{eq:shift}; the bound is the Cauchy--Schwarz inequality for the centered vectors. \hfill$\square$

By Lemma~\ref{lem:shift}, a statistic sees membership only through the alignment of its gradient with the prompt-specific part of the teacher direction.
Signals that every prompt receives, such as the student's drift toward the teacher's style, cancel between the two arms.

\noindent\textbf{Settings.}
We distill Qwen2.5-7B~\cite{yang2024qwen25} from Qwen3-32B~\cite{yang2025qwen3} with masked prompts for one epoch on 65.6k WildChat prompts~\cite{zhao2024wildchat}, of which 4.7k come from a random submitted arm; the teacher regenerates every response at its default sampling recipe.
We evaluate on 1563 submitted and 1603 withheld test prompts.
We also audit the released OLMo-2-1124-7B-SFT model~\cite{olmo2024olmo2}, whose SFT mixture contains WildChat prompts with their original GPT-4 responses, which no public teacher regenerated, so \method does not apply to it; we compare those prompts with propensity-matched WildChat prompts in none of its training mixtures.
Every audit follows its published configuration and released code where available, and open hyper-parameters are chosen on a development split.

\begin{table}[t]
\centering
\caption{AUC of prompt-only audits on a Qwen2.5-7B student distilled from Qwen3-32B with masked prompts (controlled, one epoch) and on OLMo-2-1124-7B-SFT (natural, WildChat prompts in its SFT mixture vs.\ matched prompts in none of its mixtures). The two oracle rows use the training responses, which a data owner does not have.}
\label{tab:revisit}
\fontsize{8.5}{10}\selectfont
\setlength{\tabcolsep}{16pt}
\begin{tabular}{@{}lcc@{}}
\toprule
Audit & Controlled & Natural \\
\midrule
\multicolumn{3}{@{}l}{\textit{Prompt likelihood}} \\
\quad Loss~\cite{yeom2018privacy} & 0.490 & 0.515 \\
\quad Zlib~\cite{carlini2021extracting} & 0.474 & 0.507 \\
\quad Min-K\%++~\cite{zhang2025minkpp} & 0.495 & 0.514 \\
\quad User inference~\cite{kandpal2024user} & 0.498 & 0.510 \\
\quad LLM dataset inference~\cite{maini2024llm} & 0.507 & 0.508 \\
\multicolumn{3}{@{}l}{\textit{Self samples}} \\
\quad CDD~\cite{dong2024generalization} & 0.498 & 0.504 \\
\quad Self-Critique~\cite{selfcritique} & 0.494 & 0.506 \\
\quad SPV-MIA~\cite{fu2024spvmia} & 0.511 & 0.510 \\
\quad Min-kNN~\cite{minknn} & 0.497 & 0.509 \\
\quad Concentration statistic (ours) & 0.563 & 0.547 \\
\multicolumn{3}{@{}l}{\textit{Calibrated}} \\
\quad Obvious fix (calibrated features) & 0.650 & 0.601 \\
\midrule
\multicolumn{3}{@{}l}{\textit{Oracle (holds the training response)}} \\
\quad Agreement of samples with it & 0.583 & 0.635 \\
\quad Likelihood of it & 0.894 & 0.868 \\
\bottomrule
\end{tabular}
\end{table}

\nocite{
  yam2025myface,
  guo2026artwork,
  guo2024laaca,
  liu2026diffprotect,
  lin2026priorasskill,
  qian2026tdcount,
  wang2026harmreduction,
  zhao2026exploring,
  liu2026agentsurvey,
  liu2026phase,
  zhao2026metacognitive,
  yang2026pointcloud,
  zhou2026posecompass,
  li2026fedkd,
  zhao2026p2p,
  ai2026hardlabel,
  duan2026gaitprotector,
  lei2026gazesync,
  li2026safetwinnet,
  li2026w2sdefense,
  liu2026graybox,
  guo2025thesis,
  hu2025syntactic,
  li2025guardfed,
  guo2025beyond,
  li2025fairseg,
  zhao2025roptester,
  lei2025transferable,
  li2025flsurvey,
  qian2025perspective,
  qian2025t2icount,
  lei2025instant,
  zhao2025backdoorsurvey,
  guo2026affect,
  zhao2024weaktostrong,
  guo2024signature,
  qian2024semisupervised,
  guo2023siamese,
  guo2026protective,
  lin2026agentic,
  guo2026solo,
  zhao2024breaking,
  wang2025hripbench}

\subsection{The Limitations of Prompt-Likelihood Audits}
\label{sec:revisiting:prompt}

Prompt-likelihood audits rely on the latent assumption that the audited text is a training target, so that training raises its likelihood; under prompt masking, the prompt is not one.

\noindent\textbf{Results.}
As shown in Table~\ref{tab:revisit}, the loss, zlib, Min-K\%++, user-inference, and dataset-inference audits reach AUCs between 0.474 and 0.507 on the controlled student and between 0.507 and 0.515 on OLMo-2-7B-SFT.
These audits find no usable trace of training in a masked prompt's likelihood, even on a real released model.

To see what masking changes, let $\Phi(\theta;x)=\lbar_\theta(x)$ be the model's mean token log-likelihood of the prompt itself.

\begin{proposition}[Prompt likelihood under masking]
\label{prop:mask}
Under Assumption~\ref{ass:first-order}, prompt-masked training gives $\Delta_\Phi=\eta\,\E\langle\nabla\lbar(x)-\E\nabla\lbar(x),\,\tdir_x-\bar\tdir\rangle+O(\eta^2)$, which has no definite sign.
If the prompt tokens are a training target, $\Delta_\Phi$ gains the term $\eta\,\E\|\nabla\lbar(x)-\E\nabla\lbar(x)\|^2\ge0$.
\end{proposition}

This follows from Lemma~\ref{lem:shift} with $m_\Phi(x)=\nabla\lbar(x)$; when the prompt is also a target, its own pair adds $\eta\nabla\lbar(x)$ to the update.
The non-negative term is the membership signal that loss-based audits exploit~\cite{yeom2018privacy}, and masking removes it; what remains is the alignment of the prompt's own gradient with the teacher direction, which the auditor cannot control.

\subsection{The Limitations of Self-Sample Audits}
\label{sec:revisiting:self}

Self-sample audits assume that training on a prompt changes the model's own output distribution for that prompt in a recognizable way, for example by making its samples more peaked, more consistent, or more confident, which a single random teacher response per prompt need not do.

\begin{figure*}[t]
\centering
\includegraphics[width=\textwidth]{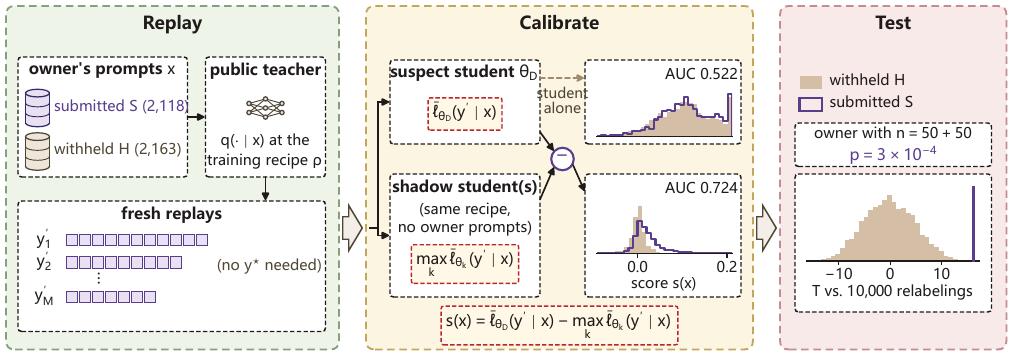}
\caption{Overview of \methodfull on one controlled audit of a Qwen2.5-7B student distilled on 130k prompts. First, the public teacher replays fresh responses at the training recipe for every owner prompt. Then the suspect student and a same-recipe shadow student, distilled on the trainer's mix without the owner's prompts, score the same replays. The student's likelihood alone barely separates submitted from withheld prompts (top), because it mixes the difficulty of each replay with the drift that distillation causes on every prompt; subtracting the shadow's likelihood removes both and yields the score $s(x)$. Finally, for an owner with 50 submitted and 50 withheld prompts, the standardized sum $T$ of the submitted scores is compared with 10{,}000 random relabelings; the owner shown has the median $p$-value among 101 owners drawn at random. Histograms are clipped to the 1st to 99th percentiles.}
\label{fig:pipeline}
\end{figure*}

\noindent\textbf{Results.}
CDD, Self-Critique, SPV-MIA, and Min-kNN reach AUCs between 0.494 and 0.511 on both models in Table~\ref{tab:revisit}, and Entropy-Noise and TPD reach 0.478 and 0.500 on the controlled student in Table~\ref{tab:main}.
A concentration statistic designed for this setting measures how much more peaked the student's next-token distribution is than that of shadow students at the high-entropy positions of its own samples.
It reaches 0.563 on the controlled student.
Calibrating self-sample signals against same-recipe shadow students helps more: the token-level calibration of Leaky Students~\cite{leaky}, applied to the student's own samples, reaches 0.622. A combination of 18 calibrated features, the obvious fix (Section~\ref{sec:exp:setup}), reaches 0.650 and is the strongest audit of the prompt or the student's own samples on this student.
Even an oracle that compares the student's samples with the actual training response, and is unavailable to the owner, reaches only 0.583.
The student thus does not reproduce the hidden response in its samples: training on one random teacher response changes the student's sample distribution too little for the sample statistics we evaluate to recover it.

\subsection{Where the Member Signal Lives}
\label{sec:revisiting:signal}

To test whether any member signal exists, we give the auditor the teacher response $\ystar$ of every owner prompt, used in training only for the submitted ones.
The resulting oracle scores the student's likelihood of $\ystar$ minus that of a fresh teacher response, relative to the same difference under the shadows.
On OLMo-2-7B-SFT, it scores the original response's summed log-likelihood relative to the base model.

\noindent\textbf{Results.}
As shown in Table~\ref{tab:revisit}, this oracle reaches 0.894 on the controlled student and 0.868 on OLMo-2-7B-SFT, far above every self-sample statistic in the table.
The member signal is strong and appears mainly as a shift of likelihood toward the training response rather than as a change of the student's own samples.
By Lemma~\ref{lem:shift}, statistics of the prompt or the student's samples see this shift only through the alignment of their gradients with $\tdir_x-\bar\tdir$, which nothing guarantees; the oracle lies outside the lemma, because its statistic contains the training response.

\vspace{0.3em}
The member trace lies in the likelihood of the responses the student was trained to imitate, which the published audits, computed from the prompt and the student's own samples, do not measure.

\section{Teacher Replay}
\label{sec:method}

Teacher replay lets the auditor reproduce the step of the training pipeline that it cannot observe.
The training response $\ystar$ is hidden, but its distribution is not: it is the public teacher's output for $x$ at the training recipe, and the auditor can sample from it at will.
The published prompt-only audits we evaluate do not take this step, because they treat the response either as unavailable, and look only at the prompt, or as the model's own, and look only at the model's samples.
As shown in Fig.~\ref{fig:pipeline} and Algorithm~\ref{alg:tr}, \method consists of three steps: it replays the teacher on the owner's prompts, calibrates the student's likelihood of the replays against same-recipe shadow students, and turns the calibrated scores into an exact owner-level test.

\subsection{Replay}
\label{sec:method:replay}

For every submitted and every withheld prompt $x$, the auditor samples $M$ responses $\yrep_1,\dots,\yrep_M\sim q(\cdot\mid x)$ from the public teacher at the training recipe $\rho$ and scores the student's mean token log-likelihood $\lbar_{\theta_D}(\yrep_m\mid x)$ of each replay, defined in Eq.~\eqref{eq:lbar}.
A replay is a fresh draw from the distribution of the hidden response, so the gradient of this statistic is $\E_{\yrep}\nabla\lbar(\yrep\mid x)=\tdir_x$, the teacher direction itself, and Lemma~\ref{lem:shift} turns this into a member shift whose leading term is non-negative when the score weights tokens as the training loss does (Section~\ref{sec:method:theory}).
A natural alternative is to score the student's own samples, as self-sample audits do; however, these samples come from the student's distribution, whose gradient need not align with $\tdir_x$. On the student of Section~\ref{sec:revisiting:self}, such audits reach an AUC of 0.650 even when calibrated against shadow students.
Another alternative is to score responses from a different, more easily available model; Theorem~\ref{thm:recipe} shows that the signal then depends on how well that model's direction aligns with the trainer's teacher, and can vanish or change sign.

\begin{algorithm}[t]
\caption{Teacher replay audit (\method).}
\label{alg:tr}
\begin{algorithmic}[1]
\REQUIRE submitted prompts $S$, withheld prompts $H$, suspect model $\theta_D$, teacher $q$ with recipe $\rho$, shadow students $\theta_1,\dots,\theta_K$, replays $M$, relabelings $B$
\FOR{each prompt $x\in S\cup H$}
\STATE draw $\yrep_1,\dots,\yrep_M\sim q(\cdot\mid x)$ at recipe $\rho$ \COMMENT{replay}
\STATE $s(x)\leftarrow$ Eq.~\eqref{eq:tr} \COMMENT{calibrate}
\ENDFOR
\STATE $z(x)\leftarrow$ standardized $s(x)$ over $S\cup H$; $T\leftarrow\sum_{x\in S}z(x)$
\FOR{$b=1,\dots,B$}
\STATE relabel $S\cup H$ uniformly at random, within strata if any; $T_b\leftarrow$ sum of $z$ over the relabeled submitted set
\ENDFOR
\RETURN $p\leftarrow(1+\#\{b:T_b\ge T\})/(1+B)$ \COMMENT{test}
\end{algorithmic}
\end{algorithm}

\subsection{Calibrate}
\label{sec:method:calibrate}

The raw likelihood $\lbar_{\theta_D}(\yrep\mid x)$ varies far more across prompts than the member shift, because some teacher responses are easy for any model and others are hard.
Distillation adds a second, larger nuisance: training on the whole mix raises the student's likelihood of teacher-style responses on every prompt, members or not.
To remove both, the auditor trains $K$ shadow students $\theta_1,\dots,\theta_K$ from the same base model with the same recipe and teacher, on other prompts from the trainer's prompt population, and computes
\begin{equation}
s(x)=\frac{1}{M}\sum_{m=1}^{M}\lbar_{\theta_D}(\yrep_m\mid x)-\max_{k\le K}\frac{1}{M}\sum_{m=1}^{M}\lbar_{\theta_k}(\yrep_m\mid x).
\label{eq:tr}
\end{equation}
A shadow student went through the same distillation as the suspect model but did not see the owner's prompts, so subtracting its likelihood removes both nuisances.
We fixed the maximum, the reference rule of Leaky Students~\cite{leaky}, before reading any result of \method.
The base model
or the teacher itself would be free references, but none of them went through the trainer's distillation, so they remove the difficulty of a replay and leave the drift.
Theorem~\ref{thm:tr} shows that this drift contributes a variance that grows with the square of the mix size, while such shadows trained on as many pairs reduce it to a term that grows linearly, and Section~\ref{sec:exp:mechanism} shows that only same-recipe shadows give a strong audit.
Shadows are trained once for a base model, teacher, recipe, and prompt population and are reused for every owner whose prompts are not in their training data.
A length-aware variant, \method-L, replaces the token mean in Eq.~\eqref{eq:tr} by the token sum divided by $\sqrt{|\yrep|}$, which weights long replays more; we chose it by mean development AUC gain among seven sequence- and token-level forms.

\subsection{Test}
\label{sec:method:test}

The auditor then standardizes the scores of all of the owner's prompts, forms $T=\sum_{x\in S}z(x)$ over the $n$ submitted prompts, and computes
\begin{equation}
p=\frac{1+\#\{b\le B:\,T_b\ge T\}}{1+B},
\label{eq:pvalue}
\end{equation}
where $T_b$ is the same statistic after a uniformly random relabeling of the owner's prompts into submitted and withheld sets of the original sizes, within strata if the owner drew $S$ within strata.
The test needs no model of the score distribution: Proposition~\ref{thm:exact} shows that it controls false positives at every level, because the owner's random choice of which prompts to submit is the only source of randomness it relies on.
A threshold on a per-prompt score, calibrated on public data, is only as valid as the match between the public data and the owner's prompts, the weak point that careful evaluations of membership inference identified~\cite{duan2024membership,das2024blind}.
The owner's randomization removes this dependence, and Proposition~\ref{thm:power} gives how many prompts an owner needs.
We use $M=1$, $K=2$, and $B=10{,}000$ by default and report $M=5$ as \method-M.
With only a set $C$ of candidate teachers or recipes (capability~(2)), the auditor runs one test per candidate and rejects when $|C|\min_c p_c\le\alpha$, which keeps the level of Proposition~\ref{thm:exact} by the Bonferroni inequality whatever the dependence among the tests.
Algorithm~\ref{alg:tr} summarizes steps.

\subsection{Theoretical Analysis}
\label{sec:method:theory}

We sketch each proof after its statement; Section~\ref{sec:exp} checks the predicted trends on real students trained with AdamW.

Let $N$ be the number of prompts in the training mix outside the owner's, and let $\mu(x,\yrep)$ and $v(x,\yrep)$ be the conditional mean and variance of $\langle\nabla\lbar(\yrep\mid x),\nabla\lbar(\ystar_i\mid x_i)\rangle$ over a random pair $(x_i,\ystar_i)$ of that mix.

\begin{theorem}[Member shift and calibration of \method]
\label{thm:tr}
Let the reference model be independent of the owner's assignment. Under Assumption~\ref{ass:first-order}, the following hold.
(a)~The member shift of $s$ in Eq.~\eqref{eq:tr} is $\Delta_{\method}=\eta\,\E_{x\sim\Pi_O}\|\tdir_x-\bar\tdir\|^2+O(\eta^2)$, whose leading term is non-negative.
(b)~For a withheld prompt, let $V$ be the variance of $s$ without the term of the $n$ submitted pairs, a term that does not involve the reference. To first order, $V=\eta^2[N^2\mathrm{Var}(\mu)+N\,\E v]$ with the base model as reference and $V=\eta^2(1+1/K)N\,\E v$ with the mean of $K$ same-recipe shadows trained on $N$ independent pairs each from the distribution of the mix. With the maximum of Eq.~\eqref{eq:tr} over $K$ shadows trained on $N$ pairs each from that distribution, whatever their overlap with $D$, $V\le2(1+K)\eta^2N\,\E v$ to first order.
(c)~Averaging $M$ replays leaves $\Delta_{\method}$ unchanged, and the replay-induced part of the variance is divided by $M$ with the base model or the mean of shadows as reference and is $O(1/M)$ with the maximum of Eq.~\eqref{eq:tr}.
\end{theorem}
\noindent\emph{Proof sketch.} (a)~The reference does not depend on the assignment, and the gradient of a replay's likelihood has expectation $\tdir_x$, so Lemma~\ref{lem:shift} gives $\eta\,\E\langle\tdir_x,\tdir_x-\bar\tdir\rangle$. (b)~Given $(x,\yrep)$, the first-order terms of the $N$ pairs of the mix and of each shadow's pairs are independent with mean $\mu$ and variance $v$; the law of total variance gives the two expressions, and $|\max_kZ_k-c|\le\max_k|Z_k-c|$, with $Z_k$ the first-order term of shadow $k$ and $c=\eta N\mu$, bounds the maximum. (c)~Given the trained models, the $M$ replays are i.i.d. \hfill$\square$

\begin{table*}[t]
\centering
\caption{Audits of three 7B targets: AUC between submitted and withheld prompts [95\% CI] and TPR at 1\% FPR; bold marks the best AUC that an owner can obtain. Submitted and withheld prompts: \tgt{Main} 1563 and 1603, \tgt{Swap} 2772 and 2736, \tgt{Dilute-M} 2118 and 2163. No prompt lies above the 1\% threshold of CDD or Min-kNN: more than 1\% of the negatives tie at their maximum score. $^{\dagger}$On the 2769 and 2733 prompts with the method's samples. $^{\ddagger}$Withheld negatives only. The oracle holds the training responses, which owners lack. Shadows: A and B on \tgt{Main} and \tgt{Swap}, the matched one on \tgt{Dilute-M}.}
\label{tab:main}
\setlength{\tabcolsep}{8.5pt}
\begin{tabular}{@{}lrrrrrr@{}}\toprule
 & \multicolumn{2}{c}{\tgt{Main}} & \multicolumn{2}{c}{\tgt{Swap}} & \multicolumn{2}{c}{\tgt{Dilute-M}}\\
\cmidrule(lr){2-3}\cmidrule(lr){4-5}\cmidrule(lr){6-7}
Method & AUC [95\% CI] & TPR@1\% & AUC [95\% CI] & TPR@1\% & AUC [95\% CI] & TPR@1\%\\\midrule
Loss & 0.490 [0.471, 0.510] & 0.012 & 0.510 [0.494, 0.525] & 0.009 & 0.494 [0.477, 0.510] & 0.013\\
Zlib & 0.474 [0.454, 0.493] & 0.010 & 0.513 [0.497, 0.527] & 0.008 & 0.479 [0.462, 0.496] & 0.012\\
Min-K\%++ & 0.495 [0.474, 0.515] & 0.008 & 0.509 [0.494, 0.526] & 0.010 & 0.500 [0.481, 0.516] & 0.010\\
User inference & 0.498 [0.478, 0.518] & 0.008 & 0.506 [0.492, 0.522] & 0.010 & 0.504 [0.487, 0.521] & 0.010\\
LLM dataset inference & 0.507 [0.488, 0.527] & 0.010$^{\ddagger}$ & 0.518 [0.502, 0.532] & 0.008$^{\ddagger}$ & 0.511 [0.494, 0.528] & 0.013$^{\ddagger}$\\
CDD & 0.498 [0.480, 0.514] & 0.000 & 0.512 [0.499, 0.524] & 0.000 & 0.499 [0.487, 0.512] & 0.000\\
Self-Critique & 0.494 [0.473, 0.513] & 0.009 & 0.508 [0.493, 0.523] & 0.016 & 0.503 [0.485, 0.521] & 0.004\\
Entropy-Noise & 0.478 [0.457, 0.498] & 0.010 & 0.496 [0.480, 0.510] & 0.009 & 0.505 [0.488, 0.523] & 0.008\\
SPV-MIA & 0.511 [0.491, 0.532] & 0.010 & 0.500 [0.485, 0.515] & 0.008 & 0.512 [0.495, 0.529] & 0.011\\
TPD & 0.500 [0.481, 0.521] & 0.006 & 0.518 [0.503, 0.534]$^{\dagger}$ & 0.014 & 0.503 [0.486, 0.521] & 0.008\\
Min-kNN~\cite{minknn} & 0.497 [0.478, 0.517] & 0.000 & 0.516 [0.501, 0.531] & 0.000 & 0.498 [0.481, 0.515] & 0.000\\
Leaky Students (target-sampled) & 0.622 [0.603, 0.642] & 0.049 & 0.589 [0.574, 0.604]$^{\dagger}$ & 0.053 & 0.586 [0.568, 0.603] & 0.023\\
Obvious fix & 0.650 [0.631, 0.669] & 0.086 & 0.635 [0.620, 0.649] & 0.058 & 0.671 [0.654, 0.687] & 0.044\\
\textbf{\method (ours)} & \textbf{0.742} [0.724, 0.760] & 0.115 & \textbf{0.739} [0.727, 0.752] & 0.093 & \textbf{0.724} [0.709, 0.740] & 0.063\\
\midrule
\textit{Oracle: training response} & 0.894 [0.882, 0.905] & 0.542 & 0.893 [0.884, 0.901] & 0.541 & 0.880 [0.869, 0.890] & 0.498\\
\bottomrule
\end{tabular}

\end{table*}

To first order, the member shift of \method is $\eta$ times the variance of the teacher direction across the owner's prompts: it is large when distillation moves the student in a prompt-specific way.
Part (b) shows what same-recipe shadows remove: the drift term $N^2\mathrm{Var}(\mu)$ grows with the square of the training mix, while the member shift does not grow with it at all. A shadow trained on fewer pairs than the trainer, or on prompts from another distribution, leaves part of this drift.
The same derivation gives the gap to a likelihood-only oracle, which scores the training response without the fresh draw of Section~\ref{sec:revisiting:signal}: its member shift exceeds $\Delta_{\method}$ by $\eta\,\E\,\mathrm{tr}\,\mathrm{Cov}_{y\sim q(\cdot\mid x)}\nabla\lbar(y\mid x)$, the variance of the gradients of the teacher's responses, so the gap is small when these gradients vary little.
\begin{proposition}[Exact owner-level test~\cite{lehmann2005testing}]
\label{thm:exact}
If the submitted prompts are a uniformly random subset of the owner's prompts, possibly within strata defined by the prompts and their replays, and the scores are computed without using the assignment, then under $H_0$ the $p$-value in Eq.~\eqref{eq:pvalue} satisfies $\Pr(p\le\alpha)\le\alpha$ for every $\alpha\in(0,1)$ and every $B$.
\end{proposition}
\noindent\emph{Proof sketch.} Under $H_0$, the standardized scores do not depend on the random assignment, so $(T,T_1,\dots,T_B)$ is exchangeable and the rank of $T$ is at least uniform~\cite{lehmann2005testing}. \hfill$\square$

Proposition~\ref{thm:exact} makes \method verifiable in the sense of Definition~\ref{def:audit}.
If the commitment of Section~\ref{sec:problem} also covers the score, $M$, $K$, the strata, and $B$, a third party can check that none was chosen after the fact and run the same test, valid by Proposition~\ref{thm:exact}, with its own replays and shadows.
The next two results concern replays from another recipe or teacher and the number of prompts an owner needs.

\begin{theorem}[Replay recipe and teacher]
\label{thm:recipe}
Let the replays come from $q'(\cdot\mid x)$ with direction $\tdir'_x=\E_{y\sim q'}\nabla\lbar(y\mid x)$. Under Assumption~\ref{ass:first-order}, $\Delta'=\eta\,\E\langle\tdir'_x-\bar\tdir',\,\tdir_x-\bar\tdir\rangle+O(\eta^2)$. Hence $|\Delta'|\le\eta\,\mathrm{sd}(\tdir')\,\mathrm{sd}(\tdir)+O(\eta^2)$; $q'=q$ recovers $\Delta_{\method}$; and if the prompt-specific parts of $\tdir'$ and $\tdir$ are uncorrelated, the leading term vanishes, while anti-correlated parts make it negative.
\end{theorem}
\noindent\emph{Proof sketch.} Lemma~\ref{lem:shift} with $m_s(x)=\tdir'_x$, and the Cauchy--Schwarz inequality. \hfill$\square$

The auditor should therefore replay the trainer's teacher: under Assumption~\ref{ass:first-order} the training recipe gives a non-negative leading term, a sharper recipe of the same teacher can give a larger one only if its direction varies more across prompts, and a different teacher can give none.
Section~\ref{sec:exp:mechanism} finds AUCs consistent with these cases.

Our trainer's loss (Section~\ref{sec:problem}) replaces $\tdir_x$ in the training step by $h_x=\E_{y\sim q(\cdot\mid x)}[|y|\nabla\lbar(y\mid x)]$, the expected gradient of Eq.~\eqref{eq:tr} with summed token log-likelihoods, for which Theorem~\ref{thm:tr}(a) holds with $h_x$ in place of $\tdir_x$; this summed score also outperforms the obvious fix on the four targets of Table~\ref{tab:fresh} and the three scale targets of Section~\ref{sec:exp:robust}, with AUCs of 0.668 to 0.892 against 0.518 to 0.671.
The mean-token score has the member shift of Theorem~\ref{thm:recipe} with $h_x$ and $\tdir_x$ in place of $\tdir_x$ and $\tdir'_x$, and its measured value is positive on every target of Section~\ref{sec:exp} whose replays follow the trainer's teacher or teachers.

\begin{table*}[t]
\centering
\caption{AUC [95\% CI] on \tgt{Reseed}, \tgt{Dilute}, \tgt{Dilute-M}, and \tgt{Greedy}, with paired differences. \tgt{Dilute} and \tgt{Dilute-M} share one student and differ only in the shadows, so rows that use no shadow are identical, except Min-kNN, for which \tgt{Dilute} takes $k$ from \tgt{Main} and \tgt{Dilute-M} chooses it on its own development split. On \tgt{Reseed} and \tgt{Greedy}, the obvious fix omits the teacher-likelihood feature. $^{\S}$Bootstrap of the evaluation pipeline; other intervals use 2{,}000 percentile-bootstrap draws.}
\label{tab:fresh}
\begingroup\scriptsize\setlength{\tabcolsep}{14.8pt}\renewcommand{\arraystretch}{1.05}
\begin{tabular}{@{}lrrrr@{}}\toprule
Method & \tgt{Reseed} & \tgt{Dilute} & \tgt{Dilute-M} & \tgt{Greedy}\\\midrule
SPV-MIA & 0.514 [0.496, 0.532] & 0.512 [0.495, 0.529] & 0.512 [0.495, 0.529] & 0.517 [0.498, 0.535]\\
TPD & 0.500 [0.483, 0.518] & 0.503 [0.486, 0.521] & 0.503 [0.486, 0.521] & 0.512 [0.494, 0.529]\\
Min-kNN~\cite{minknn} & 0.497 [0.479, 0.515] & 0.495 [0.478, 0.513] & 0.498 [0.481, 0.515] & 0.503 [0.485, 0.520]\\
Leaky Students (target-sampled) & 0.615 [0.598, 0.631] & 0.624 [0.606, 0.641] & 0.586 [0.568, 0.603] & 0.618 [0.601, 0.634]\\
Obvious fix & 0.636 [0.619, 0.653] & 0.646 [0.630, 0.663] & 0.671 [0.654, 0.687] & 0.640 [0.623, 0.658]\\
\midrule
\textbf{\method (ours)} & 0.741 [0.726, 0.756] & 0.693 [0.677, 0.709] & 0.724 [0.709, 0.740] & 0.886 [0.875, 0.896]\\
\method-L (ours) & \textbf{0.757} [0.742, 0.770] & \textbf{0.698} [0.682, 0.713] & \textbf{0.740} [0.725, 0.755]$^{\S}$ & \textbf{0.899} [0.889, 0.908]$^{\S}$\\
Leaky Students (teacher-sampled)~\cite{leaky} & 0.709 [0.693, 0.725] & 0.690 [0.672, 0.706] & 0.658 [0.640, 0.674] & 0.805 [0.791, 0.819]\\
\midrule
\method $-$ obvious fix & +0.105 [+0.085, +0.125] & +0.047 [+0.029, +0.065] & +0.053 [+0.033, +0.073] & +0.246 [+0.230, +0.263]\\
\method $-$ Leaky Students (target-sampled) & +0.127 [+0.105, +0.151] & +0.069 [+0.052, +0.087] & +0.138 [+0.118, +0.158] & +0.268 [+0.251, +0.285]\\
\bottomrule
\end{tabular}
\endgroup

\end{table*}

\begin{proposition}[Prompts an owner needs]
\label{thm:power}
Suppose the scores are independent with variance $\sigma^2$, the used prompts are shifted by the member shift $\delta$ of the score, and a fraction $\omega$ of the $n$ submitted prompts was used, with $n$ withheld prompts as controls. For the mean-difference test, the normal approximation gives power $\Phi_{\mathcal N}\bigl(\omega\delta\sqrt{n}/\sqrt{2\sigma^2+\omega(1-\omega)\delta^2}-z_{1-\alpha}\bigr)$, so the prompts needed for power $1-\beta$ are approximately
\begin{equation}
n^\star(\omega)=\frac{(z_{1-\alpha}+z_{1-\beta})^2\,(2\sigma^2+\omega(1-\omega)\delta^2)}{\omega^2\delta^2},
\label{eq:nstar}
\end{equation}
and $n^\star(\omega)/n^\star(1)\to1/\omega^2$ as $\delta/\sigma\to0$.
\end{proposition}
\noindent\emph{Proof sketch.} The used arm is a mixture with mean $\nu+\omega\delta$ and variance $\sigma^2+\omega(1-\omega)\delta^2$, where $\nu$ is the withheld mean; the normal approximation of the difference of the arm means gives the power, and solving for $n$ gives Eq.~\eqref{eq:nstar}. \hfill$\square$

By Proposition~\ref{thm:power}, an owner whose prompts were only partly used needs about $1/\omega^2$ times as many of them.

\section{Experiments}
\label{sec:exp}

We evaluate whether \method detects the use of an owner's prompts better than the prompt-only audits of Section~\ref{sec:revisiting}, how many prompts an owner needs for a decision, which components produce the signal, and whether the signal persists across model scales, model families, and teachers.

\subsection{Experimental Setup}
\label{sec:exp:setup}

\noindent\textbf{Targets.}
Unless stated otherwise, every target is a Qwen2.5 base model~\cite{yang2024qwen25} distilled from Qwen3-32B~\cite{yang2025qwen3} by prompt-masked supervised fine-tuning for one epoch on English single-turn WildChat prompts~\cite{zhao2024wildchat}, with every response regenerated by the teacher at its default sampling recipe (Qwen3-32B in non-thinking mode, temperature 0.7, top-$p$ 0.8, top-$k$ 20, at most 1{,}536 new tokens). Students are trained with AdamW at learning rate $2\times10^{-5}$ with linear decay and 3\% warmup, effective batch size 128, and maximum length 2{,}048 tokens. Before the random split, we drop prompts flagged by moderation, toxicity, or jailbreak filters.
A random split assigns the owner's prompts to a submitted arm, which the trainer uses, a withheld arm, and a placebo arm that no model sees, used only to check false positives.
\tgt{Main} is the 7B student of Section~\ref{sec:revisiting}, trained on 65.6k prompts of which 4.7k are submitted.
\tgt{Swap} exchanges the submitted and withheld arms and uses another training seed, and \tgt{Reseed} repeats \tgt{Main} with a fresh seed.
\tgt{Dilute} doubles the training mix to 130k prompts, \tgt{Greedy} is trained on greedy teacher responses, and \tgt{Scale-3B}, \tgt{Scale-7B}, and \tgt{Scale-14B} are trained on a 32k-prompt mix that contains about 2k submitted prompts.

\noindent\textbf{Shadow students.}
Shadow students are trained like the targets on prompts outside the owner's arms, with $K=2$ by default.
Shadow A is trained on the public part of the trainer's mix plus 5k other prompts (capability~(4)).
Shadow B is trained on 64.1k prompts disjoint from the trainer's mix, and with it alone \method reaches 0.695 on \tgt{Main} and 0.695 on \tgt{Swap}, above every baseline in Table~\ref{tab:main}; both prompt sets are subsets of the \tgt{Dilute} mix.
\tgt{Dilute-M} audits the \tgt{Dilute} student with one matched shadow, trained on the public part of its mix, that is, the mix without the owner's prompts.
The scale targets and the OLMo-2 student of Section~\ref{sec:exp:robust} have one shadow each, trained only on disjoint prompts.

\noindent\textbf{Baselines.}
We compare with the prompt-likelihood audits loss~\cite{yeom2018privacy}, zlib~\cite{carlini2021extracting}, Min-K\%++~\cite{zhang2025minkpp}, user inference~\cite{kandpal2024user}, and LLM dataset inference~\cite{maini2024llm}; the self-sample audits CDD~\cite{dong2024generalization}, Self-Critique and Entropy-Noise~\cite{selfcritique}, SPV-MIA~\cite{fu2024spvmia}, TPD~\cite{tpd}, and Min-kNN~\cite{minknn}; and two calibrated audits with our shadows, the prompt-only form of Leaky Students~\cite{leaky} and the obvious fix.
The obvious fix is an $\ell_2$-regularized logistic regression, fitted on a development split, over 18 features of the student's own samples: a Leaky-style token gap against the shadows, reference-calibrated CDD, five divergence-in-behavior features~\cite{diba} calibrated against three references, and the teacher's likelihood of these samples.

\noindent\textbf{Metrics.}
We report the AUC between submitted and withheld prompts with a 95\% bootstrap confidence interval, and the true-positive rate at a 1\% false-positive rate (TPR@1\%), where the negatives are the withheld and placebo prompts.
Differences between methods are paired on identical prompts and tested with one-sided DeLong tests, Holm-corrected within each family of comparisons.
At the owner level, we simulate 1{,}000 owners for each size $n$, each with $n$ submitted and $n$ withheld prompts, and report $n^\star$, the smallest $n$ at which the test of Eq.~\eqref{eq:pvalue} rejects at $\alpha=0.01$ for 80\% of owners.
Evaluation applies one drop list, fixed before any score is read, to all methods, and owner-level results use only statistics whose placebo owners are rejected at $\alpha=0.01$ in at most 2\% of cases, a screen fixed in advance.
Owner-level tests balance and relabel the prompts within the 27 joint terciles of prompt length, replay length, and prompt date, which keeps Proposition~\ref{thm:exact} valid.

\subsection{Main Results}
\label{sec:exp:main}

\begin{figure*}[t]
\centering
\includegraphics[width=\textwidth]{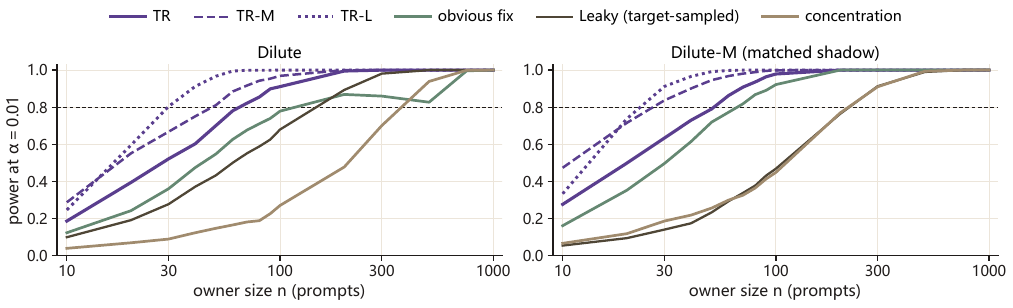}
\caption{Owner-level power at $\alpha=0.01$ versus the number $n$ of submitted (and withheld) prompts; $n^\star$ is where a curve crosses the dashed 0.8 line.}
\label{fig:owner_power}
\end{figure*}

\noindent\textbf{Comparison with the Table~\ref{tab:main} baselines.}
As shown in Table~\ref{tab:main}, the published prompt-likelihood and self-sample audits reach AUCs between 0.474 and 0.518 on all three targets, and the two calibrated audits reach between 0.586 and 0.671.
Min-kNN reaches 0.495 to 0.516 on all six targets of Tables~\ref{tab:main} and~\ref{tab:fresh}.
\method outperforms all these audits, with an AUC gain over the obvious fix of +0.092 on \tgt{Main} and +0.105 on \tgt{Swap} (Holm-corrected $p\le$ \ensuremath{6.6\times10^{-15}}).
At a 1\% false-positive rate, \method detects 0.115 of the submitted prompts of \tgt{Main}, against 0.086 for the obvious fix and at most 0.012 for the prompt-likelihood and self-sample audits.

\begin{table}[t]
\centering
\caption{Prompts an owner needs: $n^\star$ submitted and $n^\star$ withheld prompts give power 0.8 at $\alpha=0.01$ (1{,}000 simulated owners per $n$, stratified design; shadows A and B on \tgt{Dilute}, the matched shadow on \tgt{Dilute-M}); brackets: 95\% intervals over 200 bootstrap replicates of the owner's prompts; $>x$: an upper end not reached on the tested sizes, with $x$ the fifth largest replicate value.}
\label{tab:owner}
\begingroup\scriptsize\setlength{\tabcolsep}{12pt}\renewcommand{\arraystretch}{1.05}\def\stk#1{\begin{tabular}[t]{@{}l@{}}#1\end{tabular}}
\begin{tabular}{@{}lrr@{}}\toprule
Statistic & \tgt{Dilute} & \tgt{Dilute-M}\\\midrule
\textbf{\method (ours)} & 64 [50, 110] & 51 [37, 62]\\
\method-M (ours) & 48 [35, 65] & 27 [21, 35]\\
\method-L (ours) & 30 [27, 35] & 23 [20, 27]\\
\stk{Leaky Students (teacher-sampled)\\\cite{leaky}} & 55 [40, 121] & 63 [48, 80]\\
Obvious fix & 118 [72, $>750$] & 66 [50, 93]\\
Leaky Students (target-sampled) & 148 [93, 240] & 221 [153, 403]\\
Concentration statistic & 371 [210, $>634$] & 219 [145, 357]\\
\midrule
Oracle: training response & $\le 10$ [$\le 10$, 10] & $\le 10$ [$\le 10$, 11]\\
\bottomrule
\end{tabular}
\endgroup

\end{table}

\noindent\textbf{Generality across targets.}
\method improves the AUC over the obvious fix by +0.047 to +0.105 on \tgt{Reseed}, \tgt{Dilute}, and \tgt{Dilute-M} (Table~\ref{tab:fresh}; Holm-corrected $p\le$ \ensuremath{2.6\times10^{-7}}).
On the three scale targets of Section~\ref{sec:exp:robust}, where the fix has 12 features, the gain is +0.069 to +0.194.
On the targets of Table~\ref{tab:fresh}, \method-L adds +0.005 to +0.016 to the AUC of \method and raises the TPR@1\% of \tgt{Reseed} from 0.093 to 0.226.
On \tgt{Greedy}, the limiting case, the replay is decoded greedily like the training response, and \method reaches 0.886 against 0.911 for the likelihood-only oracle, in line with the gap derived after Theorem~\ref{thm:tr}, which is small when the gradients of the teacher's responses vary little.

\noindent\textbf{The gain comes from replaying the teacher.}
Across the six targets of Tables~\ref{tab:main} and~\ref{tab:fresh}, Leaky Students' token-level calibration reaches 0.586 to 0.624 on the student's own samples and 0.658 to 0.805 on the same replays as \method. On these replays it is on par with \method on \tgt{Dilute} and below it elsewhere; the paired AUC gap is +0.032 to +0.081 on \tgt{Swap}, \tgt{Reseed}, \tgt{Dilute-M}, and \tgt{Greedy}, each with a 95\% interval above 0.

\subsection{Owner-Level Audits}
\label{sec:exp:owner}

\noindent\textbf{An owner needs a few dozen prompts when all were used.}
In Table~\ref{tab:owner} and Fig.~\ref{fig:owner_power}, \method-L reaches power 0.8 at $\alpha=0.01$ with 30 prompts on \tgt{Dilute} and 23 on \tgt{Dilute-M} with its matched shadow.
The obvious fix with the same shadows needs 118 and 66, over twice as many on \tgt{Dilute} and \tgt{Dilute-M} (95\% intervals of the ratio [2.36, \ensuremath{\infty}] and [2.19, 3.96]).
\method needs 64 and 51, and five replays reduce this to 48 and 27.
The concentration statistic of Section~\ref{sec:revisiting:self} needs 371 and 219 prompts, and Min-kNN needs \ensuremath{>1000} on both.
Only the oracle with the training responses needs fewer than \method-L, although the 95\% interval of the ratio to \method-L includes 1 for \method-M on \tgt{Dilute-M}.

\noindent\textbf{False positives.}
Placebo owners, whose prompts no model saw, are flagged by \method at rates between 0.006 and 0.013 at $\alpha=0.01$, close to the nominal rate, for owners of 10 to 100 prompts on both targets.
Proposition~\ref{thm:exact} guarantees the FPR when the owner's submitted prompts are a random subset.

\subsection{Why Teacher Replay Works}
\label{sec:exp:mechanism}

\begin{figure}[t]
\centering
\includegraphics[width=\columnwidth]{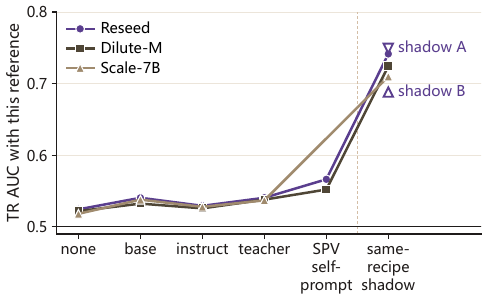}
\caption{AUC of \method with different reference models. Shadow A is trained on the public part of the trainer's mix plus other prompts, shadow B on prompts disjoint from the trainer's mix; on \tgt{Reseed}, \method uses the maximum over both, and \tgt{Dilute-M} and \tgt{Scale-7B} have one shadow each.}
\label{fig:ladder}
\end{figure}

\noindent\textbf{Reference models.}
In Fig.~\ref{fig:ladder}, the replay likelihood without a reference reaches 0.518 to 0.524, and calibrating it against the base, instruct, and teacher models or a self-prompt reference~\cite{fu2024spvmia} reaches at most 0.566.
By Theorem~\ref{thm:tr}(b), the base model leaves the shared drift in the score; the others also skipped the trainer's distillation.
Same-recipe shadows raise the AUC to 0.688--0.749.
On \tgt{Reseed}, shadow B alone gives 0.688, still above the obvious fix (0.636).

\begin{figure}[t]
\centering
\includegraphics[width=\columnwidth]{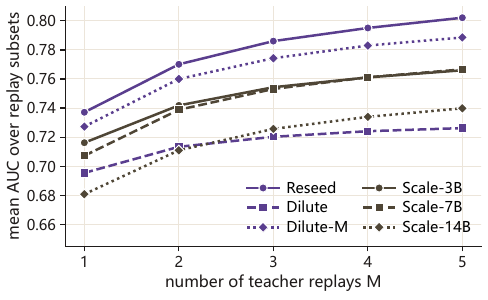}
\caption{AUC of \method as a function of the number $M$ of teacher replays per prompt, averaged over all subsets of the five replays of each size.}
\label{fig:mcurve}
\end{figure}

\noindent\textbf{Number of replays.}
Fig.~\ref{fig:mcurve} shows the AUC rising with $M$ on each of its six targets, with diminishing gains, as expected when the member shift stays fixed and the replay variance decreases as $O(1/M)$ (Theorem~\ref{thm:tr}(c)).
Five replays improve \method by +0.061 [+0.049, +0.073] on \tgt{Reseed} and +0.033 [+0.023, +0.044] on \tgt{Dilute}.
\begin{figure}[t]
\centering
\includegraphics[width=\columnwidth]{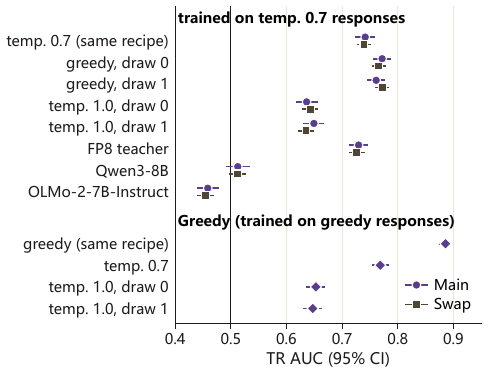}
\caption{AUC of \method when the replays come from another recipe or teacher. The two targets trained on temperature-0.7 responses are evaluated on the prompts for which every replay source is available.}
\label{fig:recipe}
\end{figure}

\noindent\textbf{Replay teacher and recipe.}
Theorem~\ref{thm:recipe} predicts that the signal depends on how well the replays align with the trainer's teacher.
Greedy replays of the trainer's teacher give 0.761 to 0.772 (Fig.~\ref{fig:recipe}), above the training recipe itself, while replays at temperature 1.0 give 0.635 to 0.649 and an 8-bit quantized copy of the teacher gives 0.727 to 0.730.
Replays from Qwen3-8B give 0.512, and replays from OLMo-2-7B-Instruct~\cite{olmo2024olmo2} give 0.454 to 0.458, below chance, as Theorem~\ref{thm:recipe} allows for an anti-aligned teacher.
On \tgt{Greedy}, the training recipe gives 0.886 and temperature-0.7 replays 0.768.
\method measures the student's attraction to the trainer's teacher, and the auditor gains most when it replays that teacher at or below its training temperature.

\begin{figure}[t]
\centering
\includegraphics[width=\columnwidth]{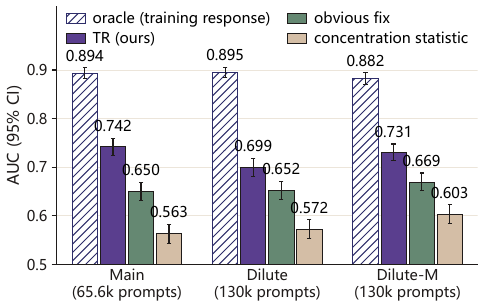}
\caption{AUC on 65.6k-prompt and 130k-prompt mixes, evaluated on the same 1563 submitted and 1603 withheld prompts.}
\label{fig:dilution}
\end{figure}

\noindent\textbf{Dilution.}
By Theorem~\ref{thm:tr}(b), the drift a reference must remove grows with the size of the training mix, while the member shift does not.
On the prompts of \tgt{Main}, doubling the mix from 65.6k to 130k prompts leaves the oracle unchanged (0.894 and 0.895; Fig.~\ref{fig:dilution}).
It lowers \method from 0.742 to 0.699 with shadows trained on subsets of the mix and to 0.731 with the matched shadow, so the shadows' mismatch with the trainer's mix causes most of the loss.
\method stays above the obvious fix in all three settings.

\subsection{Model Scale, Family, and Teacher}
\label{sec:exp:robust}

\begin{figure}[t]
\centering
\includegraphics[width=\columnwidth]{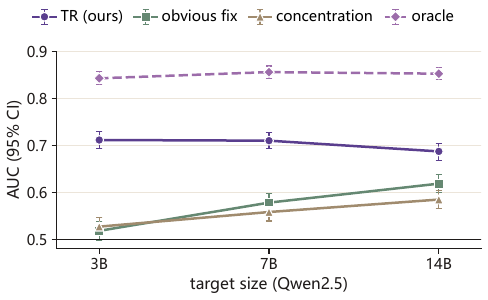}
\caption{AUC versus student size on a 32k-prompt mix with about 2k submitted prompts; shadow students are trained on disjoint prompts.}
\label{fig:scale}
\end{figure}

\noindent\textbf{Model scale.}
\method reaches 0.711, 0.710, and 0.687 on the 3B, 7B, and 14B students (Fig.~\ref{fig:scale}) and outperforms the obvious fix at all three student sizes (Holm-corrected $p\le$ \ensuremath{2.6\times10^{-7}}).
Five replays raise it to 0.766, 0.767, and 0.740.

\noindent\textbf{Model family and teacher.}
On an OLMo-2 7B student trained on the same mix, whose base model shares neither the tokenizer nor the lineage of the teacher, \method reaches 0.729 against 0.520 for the obvious fix.
With phi-4~\cite{abdin2024phi4} in place of Qwen3-32B as the teacher of the Qwen2.5-7B student on this mix, at the same sampling recipe, \method reaches 0.673 against 0.626.
\FloatBarrier

\FloatBarrier
\section{Conclusion}
\label{sec:conclusion}

When an open-weight model is post-trained on prompts masked from the loss, with responses regenerated by a public teacher, the trace of training is a first-order shift toward the teacher's responses, and neither the prompt nor the model's own samples measure it directly.
Accordingly, the published prompt-likelihood and self-sample audits we evaluated stay at or near chance in this regime, where a data owner holds only their prompts and asks whether the model was post-trained on them.
We proposed \methodfull, which replays the public teacher at the training recipe, calibrates the student's likelihood against same-recipe shadow students, and decides with an exact owner-level randomization test.
On controlled students of various size that saw each submitted prompt once, in mixes of up to 130k prompts, \method, replaying every teacher the trainer used, with shadows from the trainer's prompt population, attained a higher AUC than every audit we evaluated that scores the prompt or the student's own samples.
Its length-aware variant needed fewer than half as many prompts as the strongest of these audits for an owner-level decision at $p<0.01$ on a diluted mix, whether its shadows are trained on part or all of the mix outside the owner's prompts.

\bibliographystyle{IEEEtranN}
\bibliography{refs}

\end{document}